\documentclass[10pt,letterpaper]{applemlr}

\usepackage{amsmath,amssymb,mathtools,xspace,enumitem,url}
\usepackage{longtable,array,tabularx,alltt,float,needspace,colortbl}
\usepackage{fix-cm}
\usepackage{pifont}
\usepackage{adjustbox}
\usepackage{tikz}

\newcolumntype{Y}{>{\raggedright\arraybackslash}X}
\newcolumntype{R}{>{\raggedleft\arraybackslash}X}
\definecolor{kblue}{HTML}{2369A8}
\definecolor{korange}{HTML}{D87525}
\definecolor{kpale}{HTML}{EEF5FA}
\definecolor{titlegray}{HTML}{F2F2F2}
\definecolor{titleink}{HTML}{122B2C}
\definecolor{brandteal}{HTML}{089888}
\definecolor{brandorange}{HTML}{F08820}
\definecolor{cmarkgreen}{HTML}{1E8E3E}
\definecolor{xmarkred}{HTML}{D93025}
\colorlet{acc}{kblue}
\colorlet{acc2}{korange}
\colorlet{oursrow}{kpale}

\hypersetup{
  colorlinks=true,
  linkcolor=kblue,
  citecolor=kblue,
  urlcolor=kblue,
  pdftitle={JEV-WAM: In-Context Learning from Human Ego Demonstrations},
  pdfauthor={Wenzhen Li, Weitao Ma, Chenxu Zhang, Xiaofang Wu, Haojian Huang, Qiang Huang, Qichao Zhao, Yixing Song, Lei Zhang, Heng Cao, Qunyou Liu, Dongfu Yin, Haoye Dong, Shengran Guo, Wei Zhai, Chenpeng Wang, Yuhu Shan}
}

\newcommand{\method}{JEV-WAM\xspace}
\newcommand{\D}{\mathcal{D}}

\newcommand{\cmark}{\textcolor{cmarkgreen}{\ding{51}}}
\newcommand{\xmark}{\textcolor{xmarkred}{\ding{55}}}

\makeatletter
\DeclareRobustCommand\onedot{\futurelet\@let@token\@onedot}
\def\@onedot{\ifx\@let@token.\else.\null\fi\xspace}

 \def\vs{\emph{vs}\onedot}

\makeatother

\titlespacing*{\section}{0pt}{2.2ex plus .4ex minus .2ex}{0.90ex}
\titlespacing*{\subsection}{0pt}{1.65ex plus .3ex minus .2ex}{0.65ex}
\titlespacing*{\subsubsection}{0pt}{1.35ex plus .3ex minus .2ex}{0.55ex}
\titlespacing*{\paragraph}{0pt}{1.0ex plus .25ex minus .15ex}{0.55em}

\AtBeginDocument{%
  \setlength{\abovedisplayskip}{5pt plus 1.5pt minus 1.5pt}%
  \setlength{\belowdisplayskip}{5pt plus 1.5pt minus 1.5pt}%
}
\setlist{itemsep=1.5pt, topsep=2pt, parsep=0pt}

\allowdisplaybreaks[1]

\newlength{\colw}
\AtBeginDocument{\setlength{\colw}{0.76\textwidth}}

\newcommand{\fitwide}[1]{\adjustbox{max width=\textwidth}{#1}}

\newcommand{\urlproject}{https://primorlee.github.io/JEV-WAM/}
\newcommand{\urlcode}{https://github.com/primorLee/JEV-WAM}
\newcommand{\urlweights}{https://huggingface.co/wenqqqq/JEV-WAM}
\newcommand{\urldata}{https://huggingface.co/datasets/wenqqqq/JEV-WAM}

\newcommand{\linkicon}[1]{\raisebox{-0.22em}{\includegraphics[height=1.14em]{assets/icons/#1}}}

\newcommand{\projectlinks}{%
  \href{\urlproject}{\linkicon{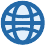}\hspace{0.32em}\sffamily\fontseries{b}\selectfont Project Page}\hspace{1.45em}%
  \href{\urlcode}{\linkicon{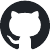}\hspace{0.32em}\sffamily\fontseries{b}\selectfont Code}\hspace{1.45em}%
  \href{\urlweights}{\linkicon{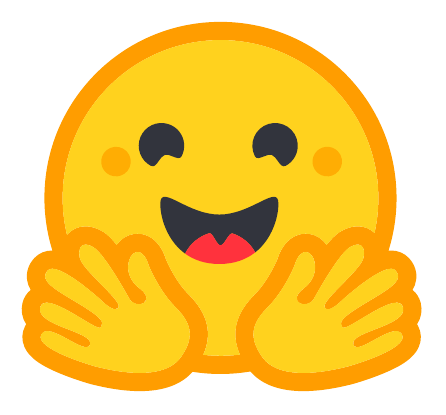}\hspace{0.32em}\sffamily\fontseries{b}\selectfont Weights}\hspace{1.45em}%
  \href{\urldata}{\linkicon{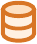}\hspace{0.32em}\sffamily\fontseries{b}\selectfont Data}}

\DeclareRobustCommand{\projectleadmark}{%
  \raisebox{0.04em}{\begin{tikzpicture}[x=0.82em,y=0.82em,baseline=0pt]
    \fill[brandorange] (0,0) -- (0,0.52) -- (0.28,0.28) -- (0.50,0.64) -- (0.72,0.28) -- (1.00,0.52) -- (1.00,0) -- cycle;
  \end{tikzpicture}}}

\renewcommand\authorformat[2][]{\mbox{\sffamily\fontseries{b}\selectfont #2\textsuperscript{#1}}}
\author[1,2,*]{Wenzhen Li}
\author[3,*]{Weitao Ma}
\author[4,*]{Chenxu Zhang}
\author[5,*]{Xiaofang Wu}
\author[6,7,*]{Haojian Huang}
\author[8]{Qiang Huang}
\author[9]{Qichao Zhao}
\author[6]{Yixing Song}
\author[10,\textdagger]{Lei Zhang}
\author[11,\textdagger]{Heng Cao}
\author[12,\textdagger]{Qunyou Liu}
\author[13,\textdagger]{Dongfu Yin}
\author[14]{Haoye Dong}
\author[15]{Shengran Guo}
\author[8]{Wei Zhai}
\author[16]{Chenpeng Wang}
\author[2,\textdagger,\projectleadmark]{Yuhu Shan}

\renewcommand{\mymaketitle}{%
  \begin{tcolorbox}[enhanced,frame hidden,colback=titlegray,arc=12pt,
    left=12pt,right=12pt,top=8pt,bottom=8.5pt,before skip=0pt,after skip=5pt]
    \setlength{\parindent}{0pt}\setlength{\parskip}{0pt}
    \begin{minipage}[c]{0.79\linewidth}
      \raggedright\fontfamily{comfortaa}\fontseries{b}\fontsize{16.3}{21.2}\selectfont\color{titleink}%
      \raisebox{-0.02em}{\includegraphics[height=0.76em]{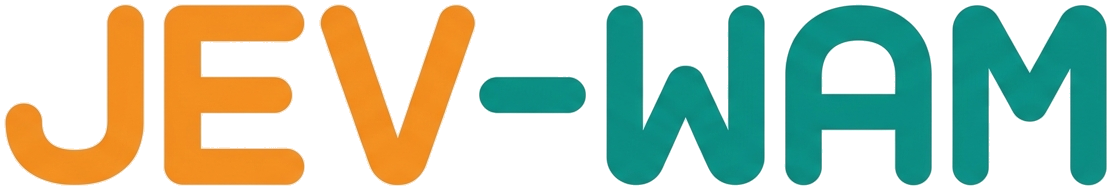}}%
      \hspace{0.09em}\textcolor{brandteal}{\flatroundbox[1.02][0.90]{:}}\hspace{0.24em}%
      \flatroundwrap[1.01][0.90]{In-Context Learning from Human Ego Demonstrations}
    \end{minipage}\hfill
    \begin{minipage}[c]{0.18\linewidth}
      \centering
      \includegraphics[width=\linewidth]{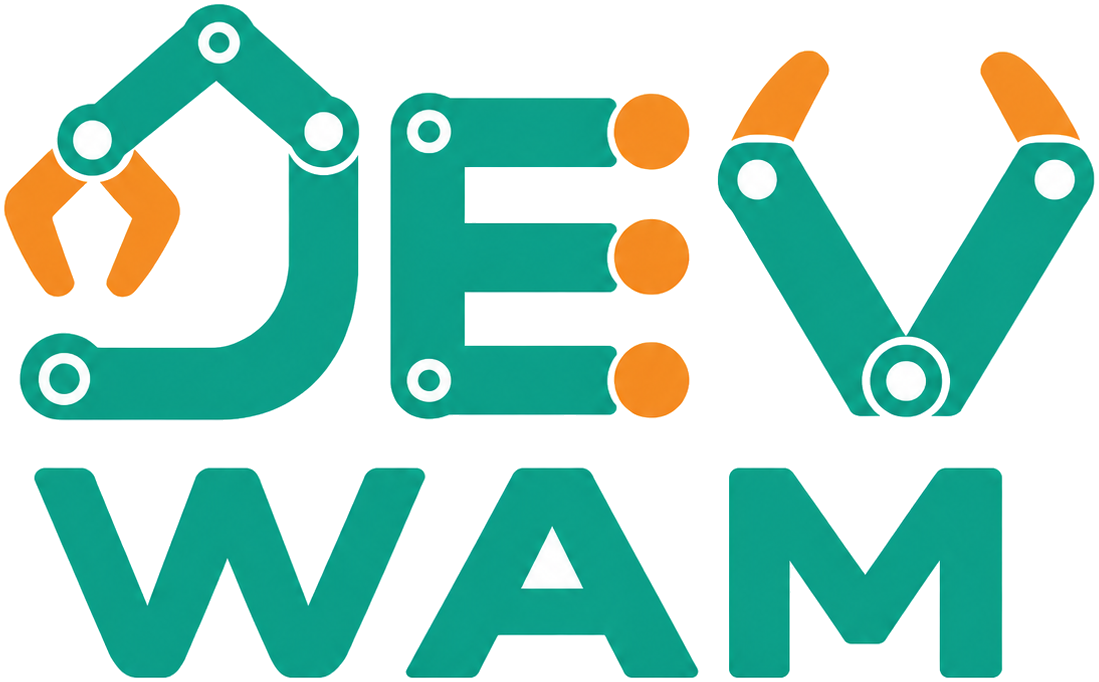}
    \end{minipage}\par\vspace{5.5pt}
    {\raggedright\fontsize{9.4}{12.2}\selectfont\authorlist\par}
    \vspace{4pt}
    {\raggedright\sffamily\color{fgcolor}\fontsize{8.1}{10.5}\selectfont
      \mbox{\textsuperscript{1}University of Macau}\quad
      \mbox{\textsuperscript{2}BYBOT Robotics}\quad
      \mbox{\textsuperscript{3}City University of Hong Kong}\quad
      \mbox{\textsuperscript{4}Imperial College London}\quad
      \mbox{\textsuperscript{5}Hunan University}\quad
      \mbox{\textsuperscript{6}The University of Hong Kong}\quad
      \mbox{\textsuperscript{7}The Hong Kong University of Science and Technology (GZ)}\quad
      \mbox{\textsuperscript{8}Fudan University}\quad
      \mbox{\textsuperscript{9}Tsinghua University}\quad
      \mbox{\textsuperscript{10}X Star Technology}\quad
      \mbox{\textsuperscript{11}Microsoft}\quad
      \mbox{\textsuperscript{12}Veloxis AI}\quad
      \mbox{\textsuperscript{13}Guangdong Laboratory of Artificial Intelligence and Digital Economy (SZ)}\quad
      \mbox{\textsuperscript{14}Sun Yat-sen University}\quad
      \mbox{\textsuperscript{15}North Carolina State University}\quad
      \mbox{\textsuperscript{16}Yixin}\par
      \vspace{2pt}
      \textsuperscript{*}Equal contribution\qquad
      \textsuperscript{\textdagger}Corresponding author\qquad
      \textsuperscript{\projectleadmark}Project lead\par}
    \vspace{4.5pt}
    {\sffamily\fontsize{9.2}{11.2}\selectfont\projectlinks\hfill{\color{fgcolor!75}December 2026}\par}
    \vspace{4.5pt}
    {\fontsize{8.85}{10.7}\selectfont\abstractlist\par}
  \end{tcolorbox}
  \FloatBarrier
}

\abstract{Humans can teach a manipulation task by showing it once. We study this problem as cross-embodiment in-context imitation: given one bare-hand video, a robot with fixed weights performs the demonstrated task in its own scene. Existing in-context imitation policies require prompts recorded in the robot's own sensorimotor space, whereas video-prompted world action models rely on thousands of paired human-robot demonstrations to bridge the embodiment gap in pixel space; in both cases, a single model must track task progress and control motion simultaneously. \method bridges the embodiment gap in action space instead: human hand and robot demonstrations are both encoded as EGO, an event-adaptive sequence of virtual-gripper poses and openings, enabling in-context imitation to be learned from independent robot trajectory pairs alone. \method also separates semantics from physics: JEV, a vision-language model aligned with EGO, selects the next segment to imitate in closed loop, and a world action model executes that segment by predicting future frames and decoding actions. On RoboTwin~2.0, \method achieves 63.1\% success in unseen scenes and 36.4\% on held-out tasks, outperforming the strongest demonstration-conditioned baseline by 16.2 and 15.0 percentage points. On a real single-arm robot, it follows uncalibrated bare-hand videos zero-shot, retaining 90\% of its robot-demonstration success without any paired human-robot data, while pixel-prompted baselines retain roughly a third.}

\begin{document}

\maketitle

\begin{figure}[!htb]
  \centering
  \includegraphics[width=\linewidth]{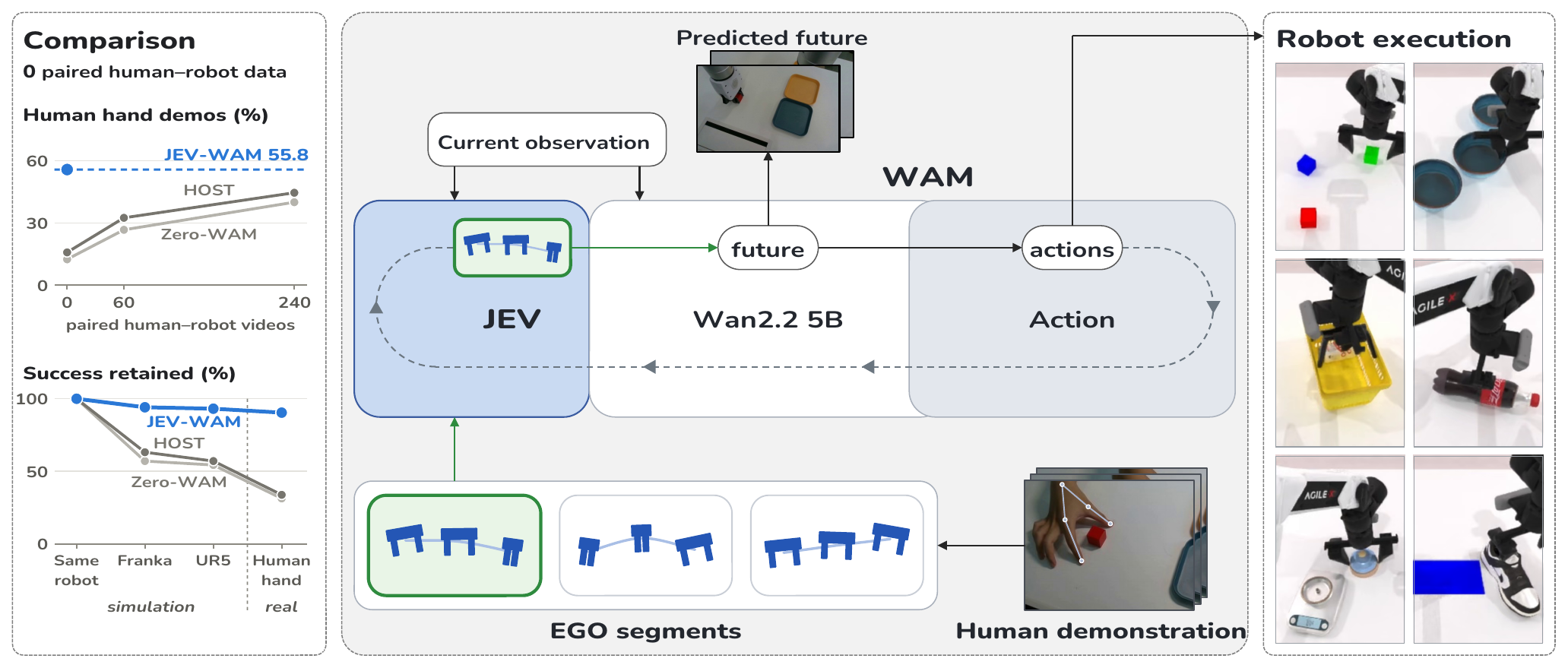}
  \caption{\textbf{Overview of \method.} Left: given bare-hand demonstrations and no paired human-robot data, \method outperforms video-prompted world action models post-trained on up to 240 pairs (top), and retains most of its success across embodiments while baselines degrade sharply (bottom). Middle: a human demonstration is encoded into EGO segments; in closed loop, JEV selects the next segment to imitate and the world action model predicts future frames and actions. Right: robot execution on RoboTwin~2.0 tasks.}
  \label{fig:teaser}
\end{figure}

\section{Introduction}
\label{sec:intro}

A person can teach a new manipulation task by showing it once.
We formulate this capability for robots as \emph{cross-embodiment in-context imitation}: given a single bare-hand demonstration as the prompt, a robot with fixed weights performs the demonstrated task in its own scene, including tasks unseen during training.

Two obstacles stand in the way (\cref{tab:compare}).
\emph{First, the embodiment gap.}
Existing in-context imitation policies~\cite{icrt,kat,bpp} (see~\cite{iclsurvey} for a survey) adapt with fixed weights but expect prompts recorded in the robot's own sensorimotor space, such as teleoperated or handheld-gripper trajectories, while Instant Policy~\cite{instantpolicy} maps hand keypoints only for simple grasping and pick-and-place.
Video-prompted policies and world action models~\cite{vid2robot,vivla,host,zerowam} accept human videos, yet learn the hand-to-robot correspondence from thousands of real~\cite{host} or tens of thousands of synthesized~\cite{zerowam} human videos paired with robot trajectories.
Approaches without paired data instead train a separate policy per task~\cite{pointpolicy,egozero,phantom,humanego}, update weights at test time~\cite{human2sim2robot,robottt,strap}, or chain hand-engineered warping, planning, retrieval, and retargeting modules~\cite{ditto,orion,rplusx,okami,demodiffusion}.
\emph{Second, conflating progress tracking with motor control.}
Current demonstration-prompted world action models pass the entire demonstration to a single network~\cite{zerowam} or crop it with a scalar progress estimate~\cite{host}, forcing one model to track high-level task progress and generate low-level motion simultaneously.

\paragraph{Bridging embodiments in action space.}
A human hand and a robot gripper differ in appearance, yet follow similar motion trajectories when performing the same task.
We therefore encode every demonstration as EGO, representing the hand as a virtual parallel gripper whose pose and opening are sampled densely around grasps and releases and sparsely during free-space transport.
Because human and robot trajectories share this format, in-context imitation can be trained on robot data alone by pairing two independent trajectories of the same task as demonstration and query.
At test time, the EGO sequence of a bare human hand directly replaces the robot prompt without any paired human-robot training data.

\paragraph{Separating semantics from physics.}
Deciding which segment to imitate next is a semantic problem, whereas executing that motion in the current scene is a physical one.
JEV, a vision-language model whose visual space is aligned with EGO, reads the encoded demonstration and selects the next segment in closed loop from the robot's current observations; a world action model conditioned on that segment then predicts future frames and decodes actions (\cref{fig:teaser}).
This division allows step selection to draw on pretrained vision-language priors rather than scarce robot data, limits the world action model to short motion segments, and shields segment selection from the hand-robot visual gap because JEV never observes demonstration pixels.

On RoboTwin~2.0~\cite{robotwin2}, where demonstration and query come from separate recordings and no future query state is provided, \method trained on 30 tasks reaches 63.1\% success in unseen scenes and 36.4\% on seven held-out tasks, exceeding the strongest demonstration-conditioned baseline (HOST~\cite{host}) by 16.2 and 15.0 percentage points.
When two demonstrations in the same scene specify different targets, \method follows the prompted target in 71.5\% of runs with a 6.0\% wrong-target rate.
On a real single-arm robot, uncalibrated bare-hand videos recorded by another person at a separate table yield 55.8\% success, retaining 90\% of its robot-demonstration performance; pixel-prompted baselines retain roughly a third, and both HOST and Zero-WAM remain below \method even when 240 paired human-robot videos are added to their post-training.

Our main contributions are threefold:
\begin{itemize}
  \item \textbf{Action-space prompts without paired data.} EGO represents human and robot demonstrations in a shared action space, allowing in-context imitation trained solely on independent robot trajectory pairs to transfer zero-shot to bare human hands (90\% retention on a real robot) and to unseen Franka and UR5 arms (at least 93\% in simulation).
  \item \textbf{Decoupled semantic selection and physical execution.} JEV aligns EGO with a vision-language model's visual space and selects segments in closed loop, improving success by 14.5 points in unseen scenes and 19.7 points on held-out tasks over whole-demonstration conditioning, within 3.6 points of human-annotated segments.
  \item \textbf{Controlled ablations across embodiments and data scales.} Replacing EGO with RGB segment frames lowers success by 9.7 points in unseen scenes, 25.0--26.6 points with unseen arms, and 39.1 points with bare human hands, while the gain from JEV grows from 14.5 to 22.9 points as training data drops to 25\%.
\end{itemize}

\section{Related Work}
\label{sec:related}

\begin{table}[t]
  \caption{\textbf{Comparison with related paradigms for learning from demonstrations.} An action-space prompt is represented as a motion trajectory rather than raw images. \method adapts from a single bare-hand prompt with fixed weights, trains on robot data alone, encodes prompts in action space, and pairs semantic step selection with a world action model.}
  \label{tab:compare}
  \centering
  \small
  \setlength{\tabcolsep}{4.2pt}
  \fitwide{%
  \begin{tabular}{@{}lcccccc@{}}
    \toprule
    Method / Paradigm & \begin{tabular}[c]{@{}c@{}}1-Shot Fixed\\Weights\end{tabular} & \begin{tabular}[c]{@{}c@{}}Bare-Hand\\Demo\end{tabular} & \begin{tabular}[c]{@{}c@{}}Robot-Only\\Training\end{tabular} & \begin{tabular}[c]{@{}c@{}}Action-Space\\Prompt\end{tabular} & \begin{tabular}[c]{@{}c@{}}Semantic\\Step Sel.\end{tabular} & \begin{tabular}[c]{@{}c@{}}World Action\\Model\end{tabular} \\
    \midrule
    Per-task policy (EgoZero~\cite{egozero}, HumanEgo~\cite{humanego}) & \xmark & \cmark & \xmark & \cmark & \xmark & \xmark \\
    Test-time adaptation (RoboTTT~\cite{robottt}) & \xmark & \cmark & \xmark & \xmark & \xmark & \xmark \\
    Retargeting (DITTO~\cite{ditto}, DemoDiffusion~\cite{demodiffusion}) & \cmark & \cmark & \cmark & \cmark & \xmark & \xmark \\
    Robot-prompted ICIL (ICRT~\cite{icrt}, BPP~\cite{bpp}) & \cmark & \xmark & \cmark & \xmark & \xmark & \xmark \\
    Vid2Robot~\cite{vid2robot} & \cmark & \cmark & \xmark & \xmark & \xmark & \xmark \\
    Zero-WAM~\cite{zerowam} & \cmark & \cmark & \xmark & \xmark & \xmark & \cmark \\
    HOST~\cite{host} & \cmark & \cmark & \xmark & \xmark & \xmark & \cmark \\
    \rowcolor{oursrow}
    \textbf{\method (Ours)} & \cmark & \cmark & \cmark & \cmark & \cmark & \cmark \\
    \bottomrule
  \end{tabular}}
\end{table}

\paragraph{Learning manipulation from human videos.}
Early work extracts point tracks~\cite{atm,track2act} or object flow~\cite{im2flow2act} from videos (cf.~\cite{ffr,tuned,macsurvey}) to condition robot policies, while EgoMimic~\cite{egomimic} co-trains a shared policy across human and robot trajectories.
More recent methods remove per-task robot collection by mapping hands to 3D keypoints~\cite{pointpolicy,egozero} or overlaying a rendered virtual robot~\cite{phantom} to train directly on human videos; HumanEgo~\cite{humanego} deploys zero-shot after training on 15 to 30 minutes of task-specific video.
Each of these methods still requires task-specific data collection and retraining for every new task (\cref{tab:compare}).
A training-free line instead imitates directly from a human video: DITTO~\cite{ditto} warps demonstrated trajectories using object pose estimation, R+X~\cite{rplusx} retrieves video clips and synthesizes trajectories from keypoints, and DemoDiffusion~\cite{demodiffusion} retargets hand motion before denoising with a generalist diffusion policy.
LIDEA~\cite{lidea} fits a virtual gripper to fingertips for human-robot co-training; in contrast, we use a virtual gripper strictly as a test-time prompt, with no human training data and no per-task training.

\paragraph{In-context imitation learning.}
One-shot imitation learning~\cite{duan} meta-trains policies conditioned on a single demonstration, and T-OSVI~\cite{tosvi} extends this setup to visual Transformers with cross-robot demonstrations.
Vid2Robot~\cite{vid2robot} and ViVLA~\cite{vivla} condition on human or robot prompt videos by training on paired prompt-trajectory datasets, whereas ICRT~\cite{icrt} takes same-robot teleoperated trajectories as prompts for next-token prediction with fixed weights.
Instant Policy~\cite{instantpolicy} models demonstrations and observations as point-cloud graphs and maps hand keypoints to gripper poses, though mainly for simple pick-and-place tasks.
BPP~\cite{bpp} trains on independent robot trajectory pairs of the same task and accepts handheld-gripper prompts, while RoboTTT~\cite{robottt} adapts to human videos through test-time weight updates.
Recent methods add self-execution feedback as context in Zeva~\cite{zeva}, WICL~\cite{wicl}, and Zeva-Ego~\cite{zevaego} (the last mid-trained on large-scale egocentric videos), or retrieve subtask-aligned robot clips in ICI-VLA~\cite{icivla} (see~\cite{iclsurvey} for a survey and~\cite{embodiedagentarena,worldlines,evoempirbench,robostressbench,puzzlemixescape2026,dependeval} for recent agent evaluations).
By contrast, \method takes bare-hand human demonstrations directly, trains solely on independent robot trajectory pairs, and uses an EGO-aligned vision-language model to select segments in closed loop from that single demonstration.

\paragraph{World action models.}
World action models jointly predict future visual observations and control actions.
GR-1~\cite{gr1} and GR-2~\cite{gr2} show that large-scale generative video pretraining benefits multi-task manipulation; UVA~\cite{uva} and UWM~\cite{uwm} couple video and action generation, while LingBot-VA~\cite{lingbotva}, DreamZero~\cite{dreamzero}, and World Action Agent~\cite{worldactionagent} adapt pretrained video or world models under language and VLM conditioning.
Closest to our setting are world action models prompted with human videos.
HOST~\cite{host} trains on robot trajectory pairs followed by 5,847 real human videos paired with robot trajectories, cropping demonstration windows via a scalar progress estimator; Zero-WAM~\cite{zerowam} trains on 74.2K synthesized human-robot pairs and prepends the full encoded human video as a prefix; and WATCH~\cite{watch} pretrains on task-paired human videos.
\method differs in two respects. First, prompts are encoded in action space, removing the need for real or synthesized paired human-robot data. Second, closed-loop step selection is handled by an EGO-aligned vision-language model whose pretrained semantics go beyond scalar progress estimation, leaving the world action model to focus solely on physical execution, akin in spirit to hierarchical and agentic VLM policies~\cite{hirobot,roboharnessk1,affordanceharness,roboaware,racap,kard2026}.

\section{Method}
\label{sec:method}

\begin{figure}[tbp]
  \centering
  \includegraphics[width=\linewidth]{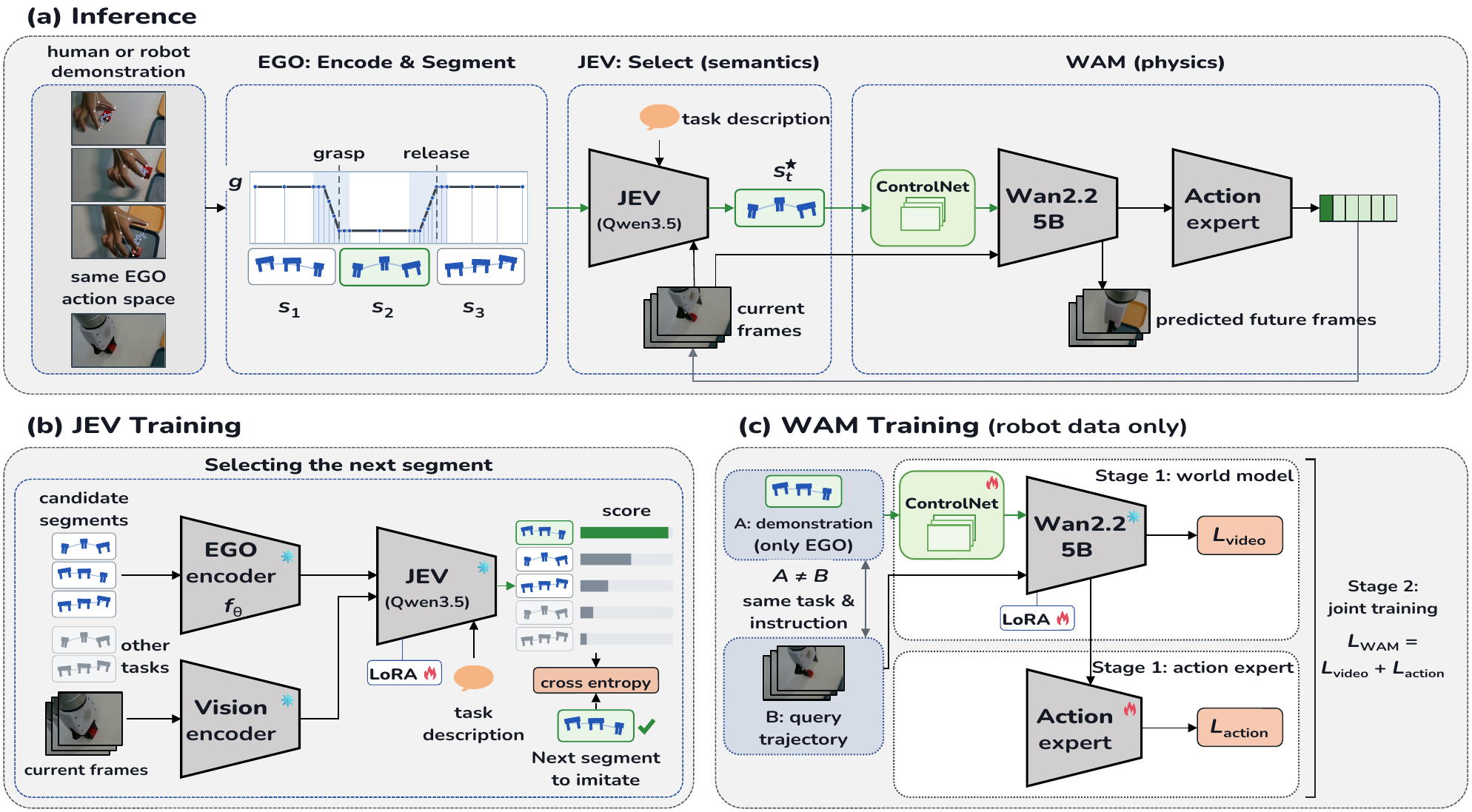}
  \caption{\textbf{Overview of the \method architecture and training pipeline.} (a)~Inference. Human and robot demonstrations share the EGO action space and are split into segments at grasps and releases. JEV selects the next segment $s_t^{\star}$ from the task description and current frames; conditioned on $s_t^{\star}$ through a control branch, the world action model predicts future frames and an action chunk. (b)~JEV training. With the EGO encoder $f_\theta$ and vision encoder frozen, LoRA is trained with cross-entropy to choose the next segment among candidates mixed with distractor segments from other tasks. (c)~World-action-model training on independent robot pairs: demonstration $A$ provides only EGO and query $B$ provides frames and actions; the two branches are trained separately and then jointly.}
  \label{fig:method}
\end{figure}

\subsection{Problem Setup}
\label{sec:setup}

Given a demonstration $D$, a task description $\ell$, and the robot's multi-view observations $O_t$ up to time $t$, our goal is to predict a future action chunk $\hat{U}_t$ that completes the demonstrated task in the robot's own scene.
Model weights stay fixed at test time; prompts come from robots during training and from bare human hands at deployment.
As illustrated in \cref{fig:method}a, \method runs in two closed-loop stages: $D$ is encoded into EGO segments $S$, JEV selects the active segment $s_t^{\star}$, and WAM predicts future frames $\hat{V}_t$ and actions $\hat{U}_t$:
\begin{equation}
\begin{aligned}
S &= \{s_1, \dots, s_N\} = \mathrm{EGO}(D), \\
s_t^{\star} &= \mathrm{JEV}(O_t, \ell, S), \qquad (\hat{V}_t, \hat{U}_t) = \mathrm{WAM}(O_t, s_t^{\star}).
\end{aligned}
\end{equation}
The robot executes the initial steps of $\hat{U}_t$, re-observes the scene, and queries JEV again in closed loop.

\subsection{EGO: Demonstrations in Action Space}
\label{sec:ego}

\paragraph{Virtual parallel gripper.}
We represent each human hand as a virtual parallel gripper.
From an egocentric video, an off-the-shelf estimator~\cite{hawor} reconstructs world-space 3D hand motion, from which five landmarks on the wrist, thumb, and index finger define the virtual gripper: the thumb-index fingertip midpoint specifies the grasp center, the inter-fingertip vector and palm normal specify the orientation, and the fingertip distance specifies the opening.
Every human hand and robot end-effector is thus represented identically by a rigid pose $T \in \mathrm{SE}(3)$ and normalized gripper opening $g \in [0, 1]$.

\paragraph{Per-step geometric encoding.}
For $T = (R, p) \in \mathrm{SE}(3)$ with position $p \in \mathbb{R}^3$ and rotation columns $R = [r_1, r_2, r_3]$, we construct the 9D pose representation
\begin{equation}
\phi(T) = [p^\top,\, r_1^\top,\, r_2^\top]^\top \in \mathbb{R}^9.
\end{equation}
At step $j$, end-effector $i \in \{\mathrm{L}, \mathrm{R}\}$ is encoded as $x_{j,i} \in \mathbb{R}^{29}$ using its identity $d_i$, global pose, inter-arm relative poses, and normalized gripper opening $g_{j,i}$:
\begin{equation}
x_{j,i} = [d_i, \phi(T_{j,i}), \phi(T_{j,i}^{-1}T_{j,\mathrm{L}}), \phi(T_{j,i}^{-1}T_{j,\mathrm{R}}), g_{j,i}].
\end{equation}
This representation explicitly captures bimanual coordination; for single-arm platforms, only the active end-effector is populated and unused entries are masked.

\paragraph{Event-adaptive temporal sampling.}
Grasps and releases span only brief instants, yet determine the causal structure of a manipulation task.
We define instants where the gripper opening transitions as \emph{events}.
EGO retains every event timestamp and allocates samples densely around each event and sparsely across free-space transport, up to a budget of 32 samples.
Each sample keeps its true normalized timestamp so that demonstrations recorded at different speeds are not uniformly time-warped.

\paragraph{Event-bounded segmentation.}
We split the EGO sequence wherever a gripper-opening transition completes, sharing the boundary frame between adjacent segments so no motion is dropped.
The resulting segments (such as approach-and-grasp or transport-and-release) form the candidate set $S$ for JEV; demonstrations without gripper transitions remain a single segment.

\paragraph{Calibration-free demonstration frame.}
A hand trajectory reconstructed from an uncalibrated egocentric camera does not share the robot's base frame.
Rather than estimating cross-domain extrinsic calibration, we express all poses within a demonstration relative to its initial camera frame and standardize coordinates using training-set statistics.
EGO therefore captures purely intra-demonstration relative motion, allowing bare-hand videos recorded in arbitrary environments to prompt the robot directly without camera-to-robot calibration.

\subsection{JEV: Reading EGO and Selecting Segments}
\label{sec:jev}

World action models synthesize plausible short-horizon motion well, yet struggle to judge long-horizon task progress.
We delegate step selection to JEV, built on the Qwen3.5-4B vision-language model~\cite{qwen35}.
Following Jev~\cite{jev}, the model chooses discretely among candidate options without generating text or actions.
Because a VLM cannot natively process numerical EGO sequences, we train JEV in two stages.

\paragraph{Stage 1: Aligning EGO with the visual space.}
A 4-layer Transformer encoder $f_\theta$ maps an EGO sequence $x$ to tokens $h_j = f_\theta(x)_j$, which we align with the visual features $z_j$ extracted by the frozen VLM vision encoder from synchronized frames $j \in J$.
Only $f_\theta$ and a lightweight reconstruction head $\mathrm{Dec}_\psi$ are trained on robot trajectories.
The alignment objective $\mathcal{L}_{\text{align}}$ combines point-wise cosine alignment $\mathcal{L}_{\text{cos}}$, an in-batch InfoNCE loss $\mathcal{L}_{\text{nce}}$ over batch pairs $\mathcal{B}$ with temperature $\tau$ to separate distinct frames, and a token-to-EGO reconstruction loss $\mathcal{L}_{\text{rec}}$ ($\lambda_c = \lambda_r = 0.1$):
\begin{align}
\mathcal{L}_{\text{align}} &= \mathcal{L}_{\text{cos}} + \lambda_c \mathcal{L}_{\text{nce}} + \lambda_r \mathcal{L}_{\text{rec}}, \\
\mathcal{L}_{\text{cos}} &= \frac{1}{|J|} \sum_{j \in J} \big(1 - \cos(h_j, z_j)\big), \\
\mathcal{L}_{\text{nce}} &= -\frac{1}{|\mathcal{B}|} \sum_{b \in \mathcal{B}} \log \frac{\exp\big(\cos(h_b, z_b) / \tau\big)}{\sum_{k \in \mathcal{B}} \exp\big(\cos(h_b, z_k) / \tau\big)}, \\
\mathcal{L}_{\text{rec}} &= \frac{1}{|J|} \sum_{j \in J} \mathrm{SmoothL1}\big(\mathrm{Dec}_\psi(h_j),\, x_j\big).
\end{align}
Once aligned, the frozen VLM reads EGO segments directly as visual tokens without seeing any demonstration pixels.

\paragraph{Stage 2: Closed-loop segment selection.}
As shown in \cref{fig:method}b, JEV receives the task description $\ell$, the robot's current three-view observations $O_t$, and the frozen EGO tokens of an augmented candidate pool $\tilde{S} = S \cup S_{\text{neg}} = \{\tilde{s}_1, \dots, \tilde{s}_M\}$, which mixes $S$ with distractor segments $S_{\text{neg}}$ from two other tasks so the selector relies on segment content rather than positional index.
Supervision reflects closed-loop state progress rather than open-loop elapsed time: if an attempted grasp fails to secure the object, the target label $m_t^{\star}$ remains the grasping segment rather than advancing prematurely.
Keeping $f_\theta$ and the vision encoder frozen, we fine-tune rank-16 LoRA~\cite{lora} adapters $\omega$ with cross-entropy:
\begin{equation}
\mathcal{L}_{\text{sel}} = -\log p_\omega\big(m_t^{\star} \mid O_t, \ell, \tilde{S}\big).
\end{equation}

\subsection{Segment-Conditioned World Action Model}
\label{sec:wam}

Built on Wan2.2-TI2V-5B~\cite{wan}, our world action model couples a video branch and an action expert.

\paragraph{Video branch.}
The video branch takes the past 1\,s of three-view observations (20\,Hz, 21 frames) and predicts the next 3\,s at $256 \times 256$ resolution per view.
Each view is encoded independently by the frozen VAE and concatenated, keeping history latents $Z^-$ clean while noising the future.
We duplicate 10 evenly spaced backbone blocks into a zero-initialized control branch~\cite{controlnet} that injects segment tokens $c_t^{\star} = f_\theta(s_t^{\star})$ via cross-attention, paired with rank-16 LoRA on backbone attention layers.

\paragraph{Action branch.}
The action expert is a 30-layer Transformer paired layer-by-layer with the video backbone in a mixture-of-transformers architecture~\cite{mot}: at each layer, action tokens attend to both video and action features, while the video branch never attends to actions.
Because the action expert has no direct bypass to the prompt, $s_t^{\star}$ guides control strictly through the video branch to decode 60 future steps of end-effector poses and gripper openings.

\paragraph{Flow-matching objectives.}
Both branches are trained with conditional flow matching~\cite{flowmatching}.
Given future video latents $Z^+$, future actions $U$, noise $\epsilon_v, \epsilon_a \sim \mathcal{N}(0, I)$, and flow times $\sigma_v, \sigma_a \in [0, 1]$, noisy targets are formed as
\begin{equation}
\tilde{Z} = (1 - \sigma_v) Z^+ + \sigma_v \epsilon_v, \qquad
\tilde{U} = (1 - \sigma_a) U + \sigma_a \epsilon_a.
\end{equation}
With velocity predictors $\hat{v}_v, \hat{v}_a$ and layer-wise video features $F_{\text{vid}}$, the branch and joint objectives (\cref{fig:method}c) are
\begin{align}
\mathcal{L}_{\text{video}} &= \mathbb{E}_{\sigma_v, \epsilon_v} \big\| \hat{v}_v(\tilde{Z}, Z^-, c_t^{\star}, \sigma_v) - (\epsilon_v - Z^+) \big\|_2^2, \\
\mathcal{L}_{\text{action}} &= \mathbb{E}_{\sigma_a, \epsilon_a} \big\| \hat{v}_a(\tilde{U}, F_{\text{vid}}, \sigma_a) - (\epsilon_a - U) \big\|_2^2, \\
\mathcal{L}_{\text{WAM}} &= \mathcal{L}_{\text{video}} + \mathcal{L}_{\text{action}},
\end{align}
where position, rotation, and gripper components in $\mathcal{L}_{\text{action}}$ are normalized separately before summation.
Training proceeds in two stages (\cref{fig:method}c): Stage~1 trains the video branch under $\mathcal{L}_{\text{video}}$ and the action expert under $\mathcal{L}_{\text{action}}$ separately, after which Stage~2 optimizes both jointly under $\mathcal{L}_{\text{WAM}}$.
During Stage-1 action training, $F_{\text{vid}}$ is computed by running the video branch on ground-truth future frames; this serves solely as training supervision and is never provided at test time.

\begin{table}[t]
  \caption{\textbf{Success rate (\%) on 12 training tasks of RoboTwin~2.0 in unseen scenes.} Mean over 5 evaluation seeds with 100 trials each (500 runs). Standard deviations and full task names appear in the supplementary material.}
  \label{tab:scene}
  \centering
  \small
  \setlength{\tabcolsep}{3.2pt}
  \fitwide{%
  \begin{tabular}{@{}lccccccccccccc@{}}
    \toprule
    Method & Cup & Bread & Can & Scale & Stack-2 & Stack-3 & Rank & Bowls-2 & Microw. & Laptop & Handover & Bottles & Avg. \\
    \midrule
    $\pi_{0.5}$~\cite{pi05} & 82.0 & 59.4 & 62.6 & 56.8 & 66.4 & 38.8 & 36.6 & 63.2 & 63.8 & \textbf{71.8} & 46.4 & 49.6 & 58.1 \\
    LingBot-VA~\cite{lingbotva} & 84.6 & 59.6 & 66.0 & 57.2 & 71.2 & 41.6 & 40.6 & 68.4 & 63.8 & 69.0 & 48.4 & 54.6 & 60.4 \\
    \midrule
    ICRT~\cite{icrt} & 75.0 & 48.2 & 39.4 & 36.6 & 54.6 & 18.4 & 11.6 & 48.4 & 36.0 & 53.6 & 26.2 & 34.2 & 40.2 \\
    Vid2Robot~\cite{vid2robot} & 72.2 & 45.0 & 30.8 & 35.8 & 50.2 & 12.6 & 6.6 & 38.6 & 34.2 & 51.2 & 22.2 & 34.0 & 36.1 \\
    Zero-WAM~\cite{zerowam} & 78.2 & 52.4 & 43.2 & 43.0 & 54.8 & 21.0 & 13.4 & 48.6 & 37.0 & 53.8 & 29.2 & 37.6 & 42.7 \\
    HOST~\cite{host} & 80.0 & 57.6 & 48.8 & 52.4 & 55.0 & 28.0 & 21.4 & 47.0 & 37.2 & 53.8 & 33.8 & 47.6 & 46.9 \\
    \midrule
    Ours (whole demo) & 82.6 & 60.6 & 57.0 & 50.4 & 59.2 & 22.4 & 17.6 & 38.0 & 46.8 & 62.2 & 39.2 & 47.2 & 48.6 \\
    Ours (RGB demo) & 80.2 & 63.0 & 56.6 & 55.0 & 56.0 & 33.2 & 27.0 & 60.6 & 50.2 & 67.0 & 43.8 & 48.2 & 53.4 \\
    \rowcolor{oursrow}
    \textbf{\method} & \textbf{85.6} & \textbf{69.2} & \textbf{67.0} & \textbf{58.8} & \textbf{71.4} & \textbf{46.8} & \textbf{41.0} & \textbf{72.0} & \textbf{70.2} & 70.0 & \textbf{49.2} & \textbf{56.0} & \textbf{63.1} \\
    \bottomrule
  \end{tabular}}
\end{table}

\subsection{Robot-Only Training and Zero-Shot Transfer}
\label{sec:train}

\paragraph{Independent demonstration-query pairing.}
Both JEV and WAM learn in-context imitation from robot trajectories alone.
For each query trajectory $B$, we sample a distinct demonstration $A$ satisfying
\begin{equation}
A \neq B, \qquad \mathrm{task}(A) = \mathrm{task}(B), \qquad \ell_A = \ell_B.
\end{equation}
Here $A$ supplies only EGO, whereas $B$ supplies current frames, future frames, and action labels.
Because $A$ and $B$ are unaligned recordings with different object layouts and speeds, the model cannot copy $A$ verbatim and must ground the demonstrated motion in scene $B$. Trajectories without a valid partner $A$ are excluded, and no human data is used.

\paragraph{Closed-loop inference and cross-embodiment transfer.}
In each control round, JEV selects $s_t^{\star}$, the video branch predicts future frames, the action expert decodes 60 steps from $F_{\text{vid}}$, and the robot executes the first 5 steps (0.25\,s) before re-observing.
Adapting to a new robot platform requires only brief post-training on robot-only trajectory pairs; at test time, monocular bare-hand EGO prompts the robot directly zero-shot.

\section{Experiments}
\label{sec:exp}

Our evaluation examines four questions: (1)~how \method compares with prior methods on unseen scenes, held-out tasks, and target-varying demonstrations; (2)~whether robot-only training transfers zero-shot across unseen embodiments, including bare human hands; (3)~how separating semantics from physics affects long-horizon control and data efficiency; and (4)~how much each design choice contributes.

\subsection{Setup}
\label{sec:exp_setup}

\paragraph{Dataset and tasks.}
Simulated experiments run on RoboTwin~2.0~\cite{robotwin2}, which provides 50 bimanual tasks with 550 trajectories each.
We hold out 6 tasks (3 for validation and 3 for testing) and add 4 longer multi-step test tasks (detailed in the supplementary material); none of these appears in any training stage.
Pairing the remaining trajectories as in \cref{sec:train} yields 30 tasks and 17,452 robot-only windows $\D$.

\paragraph{Baselines and controls.}
All models are trained by us on $\D$ (implementation details in the supplementary material).
\emph{Demonstration-conditioned baselines} receive the demonstration without language: ICRT~\cite{icrt}, Vid2Robot~\cite{vid2robot}, Zero-WAM~\cite{zerowam}, and HOST~\cite{host}, with the latter three reimplemented on \method's backbone for a controlled comparison.
\emph{Language-conditioned policies}, $\pi_{0.5}$~\cite{pi05} and LingBot-VA~\cite{lingbotva}, receive task instructions instead.
\emph{Two controls} isolate our architectural choices: \emph{whole demo} removes JEV and conditions directly on the full EGO sequence, whereas \emph{RGB demo} retains JEV but feeds WAM the selected segment's video frames instead of EGO.

\paragraph{Evaluation protocol.}
Each method is trained once.
In simulation, we report the mean over 5 evaluation seeds with 100 trials per task (20 on held-out tasks) and assess paired per-task differences on the 12 tasks of \cref{tab:scene} using a one-sided Wilcoxon signed-rank test ($p \le 0.0005$ against every baseline).
Each real-robot task is evaluated over 20 trials.

\subsection{Main Results}
\label{sec:exp_main}

\begin{table}[t]
  \caption{\textbf{New tasks and new demonstrations on RoboTwin~2.0 (\%).} Top: success on the 7 held-out test tasks (20 trials $\times$ 5 seeds). Bottom: 200 scenes, each run with two demonstrations pursuing different targets, reporting how often the robot completes the demonstrated target (Follow), the alternative target (Wrong target), and both demonstrated targets of a scene (Both right).}
  \label{tab:task}
  \centering
  \small
  \setlength{\tabcolsep}{3.6pt}
  \fitwide{%
  \begin{tabular}{@{}lccccccccc@{}}
    \toprule
    & $\pi_{0.5}$ & LingBot-VA & ICRT & Vid2Robot & Zero-WAM & HOST & Ours (whole demo) & Ours (RGB demo) & \textbf{\method} \\
    \midrule
    \multicolumn{10}{@{}l}{\emph{New tasks: success}} \\
    Rank by color & 3 & 6 & 2 & 3 & 7 & 11 & 10 & 16 & \textbf{32} \\
    Stack three bowls & 11 & 13 & 7 & 4 & 11 & 17 & 15 & 23 & \textbf{39} \\
    Dump bin & 12 & 12 & 15 & 9 & 19 & 41 & 28 & 28 & \textbf{42} \\
    Stack paper cups & 9 & 12 & 8 & 5 & 11 & 22 & 19 & 23 & \textbf{43} \\
    Stand bottle & 9 & 10 & 8 & 7 & 12 & 17 & 18 & 24 & \textbf{39} \\
    Turn pen & 7 & 9 & 5 & 3 & 9 & 14 & 14 & 18 & \textbf{33} \\
    Fold towel & 5 & 7 & 6 & 5 & 9 & \textbf{28} & 13 & 18 & 27 \\
    \rowcolor{oursrow}
    Average & 8.0 & 9.9 & 7.3 & 5.1 & 11.1 & 21.4 & 16.7 & 21.4 & \textbf{36.4} \\
    \midrule
    \multicolumn{10}{@{}l}{\emph{New demonstrations}} \\
    \rowcolor{oursrow}
    Follow $\uparrow$ & 36.3 & 38.3 & 45.3 & 33.8 & 48.0 & 52.5 & 58.0 & 55.0 & \textbf{71.5} \\
    Wrong target $\downarrow$ & 37.0 & 37.0 & 21.3 & 25.8 & 22.8 & 19.0 & 14.5 & 15.5 & \textbf{6.0} \\
    \rowcolor{oursrow}
    Both right $\uparrow$ & 7.0 & 8.0 & 19.5 & 11.0 & 22.5 & 33.5 & 39.5 & 36.5 & \textbf{55.0} \\
    \bottomrule
  \end{tabular}}
\end{table}

\paragraph{Unseen scenes.}
Across 12 training tasks spanning pick-and-place, stacking, articulated objects, and bimanual coordination in unseen layouts and initial states (\cref{tab:scene}), \method reaches 63.1\% average success and ranks first on 11 of 12 tasks.
It outperforms the strongest demonstration baseline, HOST (46.9\%), by 16.2 points (with our whole-demo and RGB-demo controls at 48.6\% and 53.4\%), with per-task margins ranging from 5.6 points on cup placement to 33.0 points on microwave opening.
Even though language instructions identify seen tasks unambiguously and make $\pi_{0.5}$ (58.1\%) and LingBot-VA (60.4\%) strong baselines here, \method still leads LingBot-VA by 2.7 points.

\paragraph{Held-out tasks.}
The 7 held-out test tasks have zero training data: two are \emph{new compositions} changing ordering or step counts, one introduces a \emph{new skill} (grasping and tilting a bin), three extend beyond four steps (cup row stacking, standing a bottle, and pen reorientation), and one folds a towel in half (\cref{tab:task}, top).
\method achieves 36.4\% average success, ranking first on 6 of 7 tasks and exceeding HOST by 15.0 points.
Language-conditioned policies fall to 8.0\% and 9.9\% because text specifies only the goal, whereas a demonstration conveys the execution sequence itself.
On the unseen tilting skill (\emph{Dump bin}), \method reaches 42.0\% by directly specifying end-effector motion; it trails HOST by 1 point only on \emph{Fold towel}, where textureless cloth provides sparse wrist-camera cues and EGO does not explicitly encode folding direction.

\paragraph{Target-varying demonstrations.}
Across 4 groups of 50 scenes (supplementary material), each scene is rolled out twice under identical layouts, random seeds, and target-agnostic descriptions, changing only between two valid demonstrations targeting different objects (\cref{tab:task}, bottom).
\method completes the demonstrated target in 71.5\% of runs with a 6.0\% wrong-target rate, and succeeds on both prompted targets within the same scene 55.0\% of the time.
Video-prompted baselines incur 3.2 to 4.3 times the wrong-target rate of \method because identifying which object is manipulated from raw pixels across mismatched scene layouts is error-prone.

\paragraph{Cross-arm transfer in simulation.}
To test embodiment invariance in simulation, we re-record the unseen-scene demonstrations on unseen Franka and UR5 arms while executing on Aloha (Table~8 in the supplementary material).
\method retains at least 93.2\% of its same-embodiment success, whereas methods conditioned on demonstration frames retain only 47.1\% to 64.4\%.
Because both EGO-based variants remain nearly unchanged while all four RGB-conditioned methods drop sharply, this invariance stems from the EGO representation itself rather than from segment selection or the backbone.

\begin{figure}[tb]
  \centering
  \includegraphics[width=\colw]{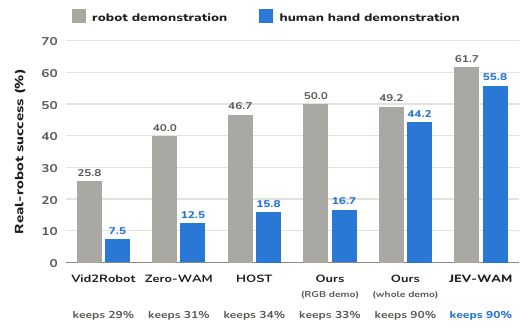}
  \caption{\textbf{Robot \vs human hand demonstrations on the real robot.} Average success over 6 tasks with zero human training data. \method retains 90\% of its success with bare human hands, whereas pixel-conditioned baselines retain roughly a third.}
  \label{fig:human}
\end{figure}

\paragraph{Real-robot transfer from bare human hands.}
We evaluate physical deployment on a single-arm Tianji robot equipped with head and wrist cameras, post-training all models for 5,000 steps on 1 hour of teleoperated robot-only trajectory pairs covering 8 tasks.
Of the 6 evaluation tasks, four appear in post-training and two are unseen: a two-step composition whose primitives appear only individually during post-training, and \emph{select}, where the demonstration specifies which of two blocks to move.
Uncalibrated bare-hand demonstrations (5 per task) are recorded by another person at a separate table with a head-mounted monocular camera, alongside 5 robot demonstrations per task as a reference (\cref{fig:human}; per-task results in the supplementary material).
Without any human training data, \method achieves 55.8\% success from bare-hand prompts and 61.7\% from robot prompts, retaining 90\% of its robot-prompted performance.
By contrast, HOST, Zero-WAM, and Vid2Robot drop from 25.8--46.7\% to 7.5--15.8\% (roughly a third), mirroring our RGB-demo control (16.7\%).
Even after adding 240 paired human-robot videos to the post-training of HOST and Zero-WAM, they reach only 44.2\% and 40.0\% on human prompts, remaining below zero-pair \method (55.8\%).
Meanwhile, language-conditioned policies match \method on the four post-trained tasks but drop to 20.0\% and 22.5\% on the two unseen tasks, where \method reaches 42.5\% from bare human hands (supplementary material).

\subsection{Dividing Semantics and Physics}
\label{sec:exp_jev}

\paragraph{Effect of closed-loop segment selection.}
Removing JEV and conditioning WAM on the entire demonstration lowers success from 63.1\% to 48.6\% on unseen scenes, from 36.4\% to 16.7\% on held-out tasks, and from 71.5\% to 58.0\% in target following (\cref{tab:scene,tab:task}).
The gap grows with task horizon: it is largest on multi-stage tasks requiring progress judgment, such as stacking two bowls (34.0 points) and stacking three blocks (24.4 points), and smallest on single-step empty-cup placement (3.0 points).
Subsampling training windows to 50\% and 25\% further widens \method's margin over whole-demonstration conditioning from 14.5 to 19.2 and 22.9 points (supplementary material), showing that pretrained VLM semantics compensate for scarce robot trajectories.

\begin{table}[t]
  \caption{\textbf{Comparison of selectors (\%) with the same world action model.} Selection accuracy on a human-reviewed test set, along with task success on unseen scenes and held-out tasks. The final row reports the human-annotated upper bound.}
  \label{tab:selector}
  \centering
  \small
  \setlength{\tabcolsep}{5.0pt}
  \begin{tabular}{@{}lccc@{}}
    \toprule
    Selector & Sel. acc. & New scene & New task \\
    \midrule
    No selection (whole demo) & -- & 48.6 & 16.7 \\
    Random segment & 24.8 & 27.4 & 7.0 \\
    Untuned VLM & 44.0 & 35.8 & 12.4 \\
    Retrieval & 57.2 & 42.9 & 17.0 \\
    JEV w/o EGO alignment & 68.8 & 48.8 & 22.0 \\
    Sequential rule & 72.3 & 51.8 & 25.4 \\
    \rowcolor{oursrow}
    \textbf{JEV} & \textbf{87.5} & \textbf{63.1} & \textbf{36.4} \\
    \midrule
    \textcolor{gray}{Human-annotated segment} & \textcolor{gray}{100.0} & \textcolor{gray}{66.7} & \textcolor{gray}{41.1} \\
    \bottomrule
  \end{tabular}
\end{table}

\paragraph{Selector comparison.}
Holding the segment-conditioned WAM fixed while varying only the selector shows that higher selection accuracy translates directly into higher task success (\cref{tab:selector}; test set details in the supplementary material).
JEV reaches 87.5\% selection accuracy and comes within 3.6 points of human-annotated oracle segments (63.1\% \vs 66.7\%), whereas selecting the wrong segment is worse than no selection at all: random segments (27.4\%) fall well below whole-demonstration conditioning (48.6\%).
An open-loop sequential heuristic that advances after every gripper-opening change achieves 51.8\% because it cannot recover when the gripper closes without securing the object, whereas JEV re-selects the grasping segment.
Finally, removing Stage-1 EGO alignment lowers success to 48.8\%, confirming that aligning EGO with the VLM's visual space is essential for accurate selection.

\subsection{Ablations}
\label{sec:exp_abl}

\begin{table}[t]
  \caption{\textbf{Ablations on RoboTwin~2.0 (\%).} Average success on unseen scenes and held-out tasks, together with follow rate on target-varying demonstrations. Each row modifies a single design choice and retrains the affected modules.}
  \label{tab:abl}
  \centering
  \small
  \setlength{\tabcolsep}{4.5pt}
  \begin{tabular}{@{}lccc@{}}
    \toprule
    Setting & New scene & New task & Follow \\
    \midrule
    \rowcolor{oursrow}
    \textbf{Full model} & \textbf{63.1} & \textbf{36.4} & \textbf{71.5} \\
    \midrule
    whole demo (w/o JEV) & 48.6 & 16.7 & 58.0 \\
    RGB demo & 53.4 & 21.4 & 55.0 \\
    \midrule
    w/o relative poses & 59.3 & 30.3 & 67.8 \\
    uniform sampling & 57.4 & 27.6 & 65.0 \\
    equal-length segments & 54.8 & 23.1 & 62.0 \\
    \midrule
    w/o future prediction & 54.2 & 19.7 & 60.5 \\
    whole demo, w/o future prediction & 44.2 & 9.4 & 50.5 \\
    \bottomrule
  \end{tabular}
\end{table}

We vary one component at a time in \cref{tab:abl} (additional ablations appear in the supplementary material).

\paragraph{Action-space \vs RGB prompts.}
Replacing EGO with raw RGB segment frames reduces average success by 9.7 points on unseen scenes, 15.0 points on held-out tasks, and 16.5 points in target following (\cref{tab:abl}).
Raw RGB frames expose the world action model to demonstration-specific backgrounds and object layouts, whereas EGO retains only end-effector motion.
Under embodiment shifts, this penalty widens to 25.0--26.6 points with unseen robot arms (Table~8) and reaches 39.1 points with bare human hand prompts.

\paragraph{EGO design choices.}
Ablating any geometric or event-driven component of EGO degrades performance across all metrics (\cref{tab:abl}).
Removing inter-arm relative poses between the left and right end-effectors costs 3.8 points overall and 6.1 points on the two coordinated bimanual tasks.
Replacing event-adaptive sampling with uniform sampling at the same 32-sample budget lowers success by 5.7 points because brief grasps and releases frequently fall between uniform timesteps.
Splitting demonstrations into equal-length windows rather than at gripper-opening transitions costs 8.3 points, since candidate segments no longer correspond to complete manipulation sub-steps.

\paragraph{Role of future video prediction.}
Bypassing video generation so the action expert reads current frames and the selected EGO segment directly reduces success by 8.9 points on unseen scenes and 16.7 points on held-out tasks (\cref{tab:abl}), showing that synthesizing future frames helps ground abstract EGO prompts into scene-specific object dynamics before decoding actions.
Moreover, closed-loop segment selection adds 14.5 points with future video prediction and 10.0 points without it, indicating that semantic selection and world modeling are complementary.

\needspace{11\baselineskip}
\section{Conclusion}
\label{sec:conclusion}

We introduced \method, a cross-embodiment in-context imitation framework that enables a robot with fixed weights to perform manipulation tasks from a single bare-hand human demonstration.
By encoding human hand and robot trajectories in the event-adaptive EGO action space, \method learns in-context imitation solely from independent robot trajectory pairs without paired human-robot data.
JEV aligns EGO with a pretrained vision-language model to select active segments in closed loop, while a segment-conditioned world action model predicts future frames and decodes actions.
On RoboTwin~2.0, \method generalizes to unseen scenes, held-out tasks, and target-varying demonstrations; on a real single-arm robot, it executes uncalibrated monocular bare-hand demonstrations zero-shot, retaining 90\% of its robot-demonstration success.
Current limitations include representing the hand as a parallel-jaw gripper, requiring modest teleoperated robot data to adapt to new platforms, and multi-second latency per control round, which we leave for future work.

\bibliographystyle{assets/plainnat}
\bibliography{main}

\end{document}